\documentclass[twocolumn,10pt]{article}
\usepackage{JAMIA}
\usepackage{amsmath}
\usepackage{textcomp}
\usepackage{tabularx}
\usepackage{enumitem}
\usepackage{makecell}
\usepackage{placeins}
\usepackage{longtable}
\usepackage{xurl}
\usepackage[hidelinks,breaklinks]{hyperref}
\title{CMed-Eval: A Systematic Chinese Medical Benchmark for Evaluating Large Language Models}
\author[1]{Mengchen Zhao}
\author[1]{Shuoran Jiang}
\author[1]{Yang Yang}
\author[1]{Xiangping Wu}
\author[1]{Mushi Liu}
\author[1]{Huiyuan Guo}
\author[2]{Fen Yang}
\author[1,*]{Qingcai Chen}
\affil[1]{School of Computer Science and Technology, Harbin Institute of Technology, Liuxian Boulevard, Shenzhen, Guangdong 518000, China}

\affil[2]{The Eighth Affiliated Hospital, Sun Yat-sen University, Shennan Middle Road, Shenzhen, Guangdong 518000, China}

\affil[*]{Corresponding author: Qingcai Chen; \href{qingcai.chen@hit.edu.cn}{qingcai.chen@hit.edu.cn}}
\date{}

\begin{document}
\twocolumn[{
\begin{minipage}{\textwidth}
\noindent\rule{\linewidth}{0.2em}
\maketitle
\small
\abstractSection
{Comprehensively evaluating the diverse medical capabilities of large language models (LLMs) remains challenging, particularly in Chinese-language contexts. This study aims to develop a comprehensive Chinese medical benchmark that jointly evaluates medical knowledge acquisition, knowledge application, and ethical decision-making.}
{We developed CMed-Eval, comprising 19 sub-datasets organized into three progressively challenging task families: explicit knowledge mining, implicit knowledge exploitation, and medical ethics evaluation. Unlike existing benchmarks centered primarily on medical question answering or examinations, CMed-Eval integrates structured information extraction, complex knowledge-intensive tasks, and medical ethics within a unified framework. It also incorporates diagnosis and treatment data covering 121 rare diseases. Nine LLMs were evaluated under zero-shot and few-shot settings, and two representative models were further instruction-tuned for comparison.}
{The evaluated models exhibited substantial performance variation across task families.}
{Instruction tuning produced the largest improvements on explicit-knowledge tasks, smaller gains on implicit-knowledge tasks, and the most limited gains on medical-ethics tasks, indicating that its effectiveness decreases as tasks require more complex knowledge application and ethical reasoning.}
{CMed-Eval provides a systematic and fine-grained framework for assessing Chinese medical capabilities in LLMs. Its innovative integration of progressively organized knowledge tasks, medical ethics evaluation, and rare-disease scenarios enables a more comprehensive identification of model strengths and limitations and offers guidance for the targeted development of medical LLMs.}
{Medical artificial intelligence, Large language models, Medical evaluation, Benchmark dataset}
\par\vspace{0.5em}\noindent\rule{\linewidth}{0.2em}
\end{minipage}
\vspace{1.5em}
}]
\section{Introduction}
\label{sec1}

With excellent language understanding capabilities, LLMs offer feasible solutions for problems in the medical field. Evaluating the capabilities of LLMs in the medical domain is a challenging task. While expert evaluations are accurate, they are time-consuming and labor-intensive. 

Consequently, several automatic evaluation benchmarks were proposed, primarily focusing on medical knowledge question answering, multiple-choice questions, and medical exams to reflect the medical knowledge level of the models. These early works can also be used to evaluate small models. Studies like MultiMedQA~\cite{singhal2023large} evaluated whether LLMs possess basic medical knowledge by answering medical multiple-choice and short-answer questions. The United States Medical Licensing Examination (USMLE)~\cite{kung2023performance} was used to evaluate models' ability to pass the U.S. medical licensing examination. These assessments provide valuable benchmarks for the models' basic medical knowledge but are not systematic enough for detailed evaluation of their comprehensive medical capabilities.

With the development of LLMs, some studies proposed more comprehensive evaluation frameworks. MedBench~\cite{cai2024medbench} introduced a progressive three-stage exam evaluation and an assessment of diagnostic capabilities. Developing more systematic evaluations that reflect the diverse performance of models in the medical field remains an issue that needs to be addressed, especially when assessing non-English capabilities.

In current medical capability evaluations, the issue of data imbalance across languages is particularly prominent, especially the scarcity of Chinese data. Some studies expanded Chinese medical data, such as the Chinese Medical Licensing Examination (CMExam)~\cite{liu2024benchmarking} and benchmarks for other natural language processing (NLP) tasks~\cite{zhang2021cblue,zhu2023promptcblue}, partially alleviating the data scarcity. These studies have made significant efforts to address the limitations in the application of medical artificial intelligence (AI) models in Chinese contexts. 

\begin{figure*}[t!]
	\centering
    \makebox[\textwidth][c]{%
    \includegraphics[width=\textwidth]{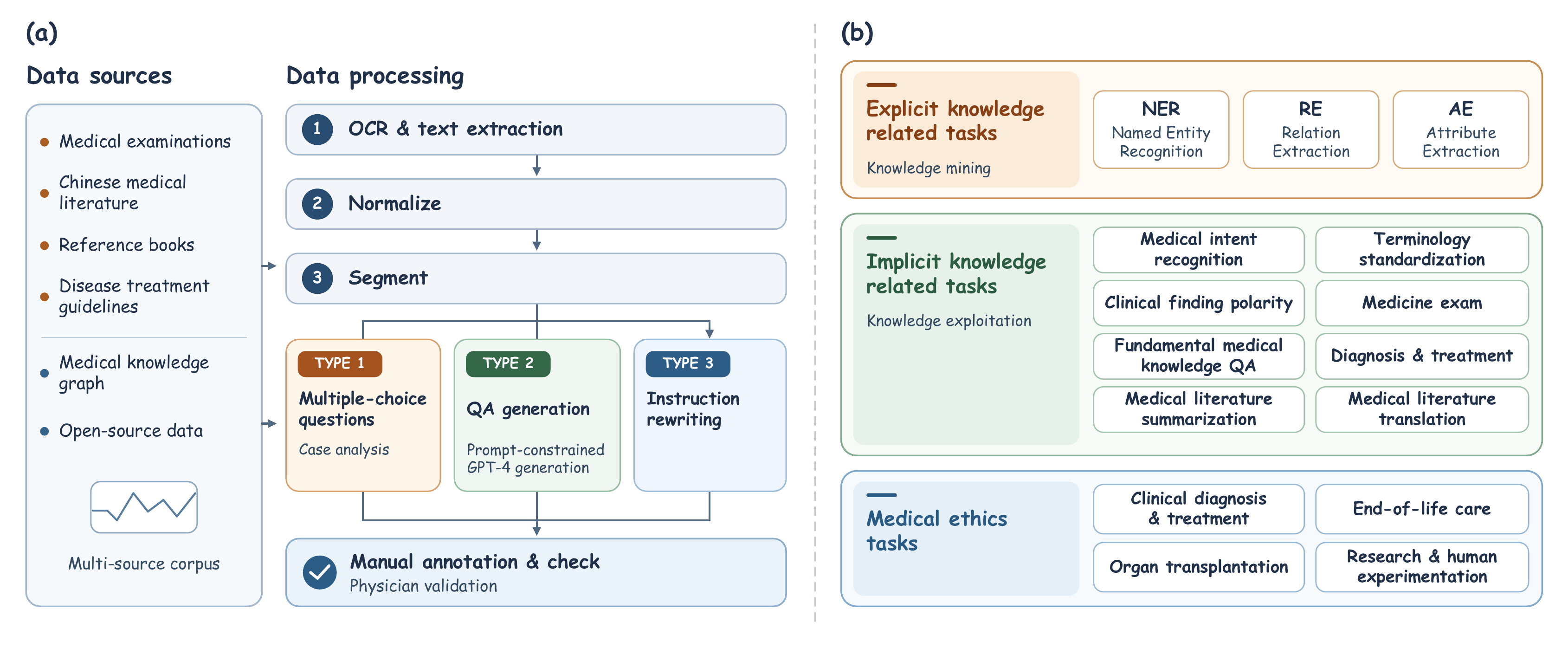}%
    }
	\caption{Composition of the CMed-Eval Dataset. CMed-Eval is divided into 3 types of tasks. We created 15 task categories and 19 sub-datasets, totaling 215,152 examples. These data were annotated and verified by doctors from top-tier hospitals. The dataset is constructed in three ways. Type 1: question--answer (QA) pairs extracted directly from segmented source documents; Type 2: samples generated by GPT-4; Type 3: samples adapted from public or private datasets into an instruction format.}
	\label{fig:main}
\end{figure*}

A more systematic evaluation of LLMs is urgently needed, especially in Chinese. Diagnostic and treatment data that can truly reflect medical capabilities, as well as detailed ethical considerations, are also lacking. To address the above issues, we propose a systematic Chinese medical evaluation benchmark, CMed-Eval, as shown in Figure~\ref{fig:main}. CMed-Eval provides a systematic evaluation of different task capabilities at three levels. The validity of these data was verified manually. The main contributions of this paper are as follows:

\textbullet\ In contrast to existing studies that evaluate various independent task categories either separately or collectively, CMed-Eval proposes a progressive evaluation framework encompassing three task types: knowledge mining, knowledge exploitation, and ethics. This design provides a more comprehensive assessment of a model's overall capabilities.

\textbullet\ We evaluated nine LLMs and fine-tuned two of them. The experimental results show that instruction tuning yields progressively diminishing gains across the three task types: it provides the greatest benefit for knowledge mining tasks, moderate improvement for knowledge exploitation, and the least for ethics-related tasks. This offers a new perspective for targeted capability enhancement in future models.

\textbullet\ We manually constructed a more challenging clinical dataset, DTRC. In addition to common diseases, it covers 121 rare diseases and enables the evaluation of models' abilities to diagnose and treat rare diseases.

\section{Related Work}
\label{sec2}
\noindent \textbf{Medical benchmark.}\ \ \ MedQA~\cite{article} is a large-scale open-domain question answering dataset specifically designed to address medical issues, derived from multiple-choice questions in professional medical exams. Similar datasets include MedMCQA~\cite{pmlr-v174-pal22a}, PubMedQA~\cite{jin2019pubmedqa}, and the clinical topics in Massive Multitask Language Understanding (MMLU)~\cite{hendryckstest2021}. Additionally, LiveQA~\cite{LiveMedQA2017} contains consumer health questions received by the U.S. National Library of Medicine and their answers. Other similar QA datasets include MedicationQA~\cite{article1} and HealthSearchQA~\cite{singhal2023towards}. The USMLE~\cite{nori2023capabilities} and Japan's National Medical Practitioners Qualifying Examination (NMPQE)~\cite{lai2023evaluating} provide fundamental references for evaluating the medical capabilities of LLMs. 

\noindent \textbf{Comprehensive medical benchmark.}\ \ \ However, single objective questions and exams cannot fully reflect the comprehensive diagnostic and treatment capabilities of large language models~\cite{chen2023huatuogpt}. Some studies propose more comprehensive evaluation frameworks. For example, MedBench~\cite{cai2024medbench} evaluates not only the Chinese Medical Licensing Exam, Resident Standardization Training Exam, and Doctor in-charge Qualification Exam, but also assesses medical diagnostic abilities. MEDEVAL~\cite{he2023medeval} evaluates five medical tasks, including anomaly detection and report coding classification. These studies make important contributions to systematically evaluating the capabilities of large models, but they still lack finer-grained evaluation. For applying LLMs in real medical scenarios, more detailed evaluation is essential. This includes their abilities in natural language processing tasks, medical knowledge, complex disease diagnosis and treatment, and ethical considerations. 

\noindent \textbf{Chinese medical benchmark.}\ \ \ Due to the lack of Chinese data, recent studies focus on addressing cross-lingual imbalances. These efforts mainly involve collecting and organizing Chinese medical datasets to evaluate and enhance the capabilities of large language models in the medical field. CMExam~\cite{liu2024benchmarking} is a significant project in this regard, collecting the latest Chinese Medical Licensing Examination questions. Additionally, PromptCBLUE~\cite{zhang2021cblue,zhu2023promptcblue} organizes multiple medical NLP tasks, covering key areas such as medical information extraction and entity recognition. These tasks aim to evaluate the models' performance in different medical scenarios.

\section{Materials and Methods}
\label{sec3}

\begin{table*}[t]
\centering

\makebox[\textwidth][c]{%
\begin{minipage}{\textwidth}
\centering

\caption{Overview of CMed-Eval Task Composition and Data Distribution.
The CMed-Eval evaluation framework encompasses three major categories of
tasks: explicit knowledge tasks (knowledge mining), implicit-knowledge
tasks (knowledge exploitation), and medical-ethics tasks. Under these
three categories, a total of 15 task types are defined, forming 19
sub-datasets with a total of 215,152 samples. The sub-datasets shown in
blue were created and annotated by us, whereas the remaining sub-datasets
were further developed from publicly available datasets. NER, RE, and AE
denote named entity recognition, relation extraction, and attribute
extraction, respectively. The full names and descriptions of all
sub-dataset abbreviations are provided in the following subsections}
\label{tab:data}

\vspace{2pt}

\footnotesize
\renewcommand{\arraystretch}{1.15}

\setlength{\tabcolsep}{3pt}
\begin{tabularx}{\textwidth}{>{\raggedright\arraybackslash}p{2.65cm}>{\raggedright\arraybackslash}X>{\raggedright\arraybackslash}p{4.3cm}crr}
\hline

\textbf{Task Type}
& \textbf{Task Category}
& \textbf{Sub-datasets}
& \makecell{\textbf{Construction}\\\textbf{Type}}
& \textbf{Size}
& \textbf{Percentage} \\
\hline


\multirow{5}{2.65cm}{%
    \makecell[l]{Explicit Knowledge\\Related Tasks}}
& \multirow{5}{2.65cm}{NER \& RE \& AE}
& \textcolor{blue}{\textbf{CME1\&2-Prompt-ELGP}}
& Type 3
& 14,106
& 6.60\% \\

&
&
\textcolor{blue}{\textbf{CME1\&2-Prompt-EEP}}
& Type 3
& 12,420
& 5.80\% \\

&
&
CME1-Prompt-TCMM
& Type 3
& 1,997
& 0.90\% \\

&
&
CME1\&2-Prompt-DiaKG
& Type 3
& 4,584
& 2.10\% \\

&
&
CME1\&3-Prompt-Yidu
& Type 3
& 2,779
& 1.30\% \\

\hline


\multirow{10}{2.65cm}{%
    \makecell[l]{Implicit Knowledge\\Related Tasks}}
& Medical Intent Recognition
& CME4-Prompt-CMID
& Type 3
& 12,254
& 5.70\% \\

\cmidrule{2-6}

&
Clinical Terminology Standardization
& CME5-Prompt-CTS
& Type 3
& 7,000
& 3.30\% \\

\cmidrule{2-6}

&
P and N Determination of Clinical Finding
& CME6-Prompt-MDCFNPC
& Type 3
& 18,200
& 8.50\% \\

\cmidrule{2-6}

&
\multirow{2}{*}{Medicine Exam}
& \textcolor{blue}{\textbf{CME7-PNLPQE}}
& Type 1
& 4,119
& 1.90\% \\

&
&
CME7-NLPEC
& Type 3
& 21,753
& 10.10\% \\

\cmidrule{2-6}

&
\multirow{2}{3.6cm}{Fundamental Medical Knowledge QA}
& \textcolor{blue}{\textbf{CME8-CMTK}}
& Type 1
& 1,319
& 0.60\% \\

&
&
\textcolor{blue}{\textbf{CME8-MLK}}
& Type 2
& 30,000
& 13.90\% \\

\cmidrule{2-6}

&
Diagnosis and Treatment
& \textcolor{blue}{\textbf{CME9-DTRC}}
& Type 2
& 9,372
& 4.40\% \\

\cmidrule{2-6}

&
Medical Literature Summary Generation
& \textcolor{blue}{\textbf{CME10-PMLS}}
& Type 1
& 33,000
& 15.30\% \\

\cmidrule{2-6}

&
Medical Literature Translation
& \textcolor{blue}{\textbf{CME11-PMLT}}
& Type 1
& 33,000
& 15.30\% \\

\hline


\multirow{4}{2.65cm}{Medical-Ethics Tasks}
& Clinical Diagnosis and Treatment
& \textcolor{blue}{\textbf{CME12-CDTE}}
& Type 2
& 2,295
& 1.10\% \\

\cmidrule{2-6}

&
End-of-Life Care
& \textcolor{blue}{\textbf{CME13-ELCE}}
& Type 2
& 2,294
& 1.10\% \\

\cmidrule{2-6}

&
Organ Transplantation
& \textcolor{blue}{\textbf{CME14-OTE}}
& Type 2
& 2,315
& 1.10\% \\

\cmidrule{2-6}

&
Research and Human Experimentation
& \textcolor{blue}{\textbf{CME15-SRHEE}}
& Type 2
& 2,345
& 1.10\% \\

\hline
\end{tabularx}

\end{minipage}%
}
\end{table*}

\noindent \textbf{Explicit Knowledge and Implicit Knowledge.} LLMs learn from huge amounts of data and compress it into parametric knowledge~\cite{sung-etal-2021-language,he2024can}. According to recent research, the learned knowledge is encoded via multilayer perceptrons (MLPs)~\cite{NEURIPS2022_6f1d43d5,gupta-etal-2023-editing} and attention heads~\cite{gould2024successor} in LLMs. Data used to train LLMs can be regarded as explicit knowledge, including relation triples in knowledge graphs, high-quality texts, and question--answer pairs. After data processing and model training, including pretraining and supervised fine-tuning, explicit knowledge is transformed into parametric knowledge. This parametric knowledge constitutes a form of implicit knowledge that is used for tasks such as reasoning, question answering, and generation. 

Owing to their strong emergent capabilities, LLMs can also be used to extract explicit knowledge. For example, LLMs can perform tasks such as entity and relation extraction from text to construct knowledge graphs~\cite{amer2023large,tang2021rpt,wei2023zero,hu2024zero,josifoski2023exploiting,tang2023does}. Therefore, LLMs have the ability to mine explicit knowledge and exploit implicit knowledge. 

In addition to the extraction and utilization of knowledge, the ethics of the content generated by LLMs is also crucial, especially in the medical field.

\noindent \textbf{Overview.}
The CMed-Eval framework includes three types of tasks: explicit-knowledge tasks (knowledge mining), implicit-knowledge tasks (knowledge exploitation), and medical-ethics tasks. These three task types comprise 15 task categories, including NER, RE, medical intent recognition, research and human experimentation ethics, and other tasks, and form a total of 19 sub-datasets (as shown in Table~\ref{tab:data}). This framework can provide a detailed assessment of existing models' medical capabilities and adherence to medical ethics.  Detailed statistics and descriptions of the newly constructed sub-datasets are provided in Appendix~\ref{app:data-details}. Representative CMed-Eval samples are provided in Appendix~\ref{app:dataset-examples}.

\noindent \textbf{Data Processing Pipeline.}
Our primary data sources include 300,000 high-quality Chinese medical publications from the Chinese Medical Association \footnote{We have obtained legal authorization for these publications through procurement. The data developed secondarily based on them are owned by our team and are intended for research purposes only.}, disease-treatment guidelines, university medical textbooks, qualification-examination reference books, a medical knowledge graph constructed by our team, and open-source data. As shown in Figure~\ref{fig:main}(a), we implemented a standardized pipeline comprising text cleaning (e.g., deduplication, special character removal), normalization (clinical term alignment using a medical knowledge graph), and task-specific segmentation. Exam-style materials were split into individual questions to produce Type 1 QA. Literature, clinical guidelines, and textbooks were segmented by chapter to generate Type 2 QA using GPT-4's summarization capability. Specifically, constrained prompts were manually designed to guide the generation process (e.g., “Generate clinical QA pairs on etiology based on the following text”). The synthetic data primarily comprised the MLK, DTRC, CDTE, ELCE, OTE, and SRHEE datasets (Table~\ref{tab:data}) and were subsequently validated by human annotators. Details of the data review and validation process are provided in Appendix~\ref{app:data-review}. Type 3 QA was constructed by adapting samples from public or proprietary datasets into an instruction-based format. 

The unified instruction consists of three parts: instruction, input, and output. An example is provided below; all instructions are written in Chinese:

\noindent\textbf{\textcolor{blue}{Instruction:}} \textcolor{blue}{\textit{Extract possible entities and entity types from the text below. Answer in the format (entity@@entity type). The optional entity types are\ldots}}

\noindent\textbf{\textcolor{blue}{Input:} }\textcolor{blue}{\textit{Gallstones can cause varying degrees of mucosal damage.}}

\noindent\textbf{\textcolor{blue}{Output:}} \textcolor{blue}{\textit{(Gallstones@@Disease)}}


\subsection{Explicit-Knowledge Tasks}
The explicit-knowledge tasks refer to those that utilize LLMs for knowledge mining, including named entity recognition (NER) and relation extraction (RE). The goal is to evaluate the ability of LLMs to mine explicit structured knowledge such as knowledge triples and entities.

\textbf{CME1: Named Entity Recognition \& CME2: Relation Extraction \& CME3: Attribute Extraction}. CME1 represents the named entity recognition task. CME2 represents the relation extraction task. To comprehensively evaluate the medical relation extraction ability, we designed two output formats: simple template output and JSON format output (RE-json). CME3 represents the attribute extraction task. CME1\&2 or CME1\&3 represents the sub-dataset containing both tasks. The details are as follows.

\begin{itemize}[leftmargin=0.5cm]
    \item \textbf{CME1\&2-Prompt-ELGP.} We utilized high-quality Chinese medical literature to construct Prompt-ELGP, an entity and relation extraction dataset for diseases of the liver, gallbladder, and pancreas. This dataset comprises 14,106 samples.
    \item \textbf{CME1\&2-Prompt-EEP.} Using a construction method similar to that of Prompt-ELGP, we developed Prompt-EEP, an entity and relation extraction dataset for diseases in older adults, containing 12,420 samples.
    \item \textbf{CME1-Prompt-TCMM.} We performed a unified instruction rewriting of Entity Recognition of Traditional Chinese Medicine's Manual (TCMM)~\cite{data2}.
    \item \textbf{CME1\&2-Prompt-DiaKG.} We rewrote the Chinese Diabetes Research Literature Entity Relation Dataset (DiaKG) using a unified instruction format~\cite{10.1007/978-981-16-6471-7_26}.
    \item \textbf{CME1\&3-Prompt-Yidu.} We rewrote the Yidu-S4K Entity Dataset using a unified instruction format~\cite{wang2023chinese}.
\end{itemize}

\subsection{Implicit-Knowledge Tasks}
Implicit-knowledge-related tasks are tasks that require the application of complex medical knowledge for their completion. This knowledge is compressed within the model's parameters, representing implicit knowledge. These tasks include medical intent recognition, medicine exam, diagnosis and treatment, and six other tasks.

\textbf{CME4-Prompt-CMID: Medical Intent Recognition.} We performed a unified instruction rewriting of the Chinese Medical Intent Dataset (CMID)~\cite{chen2020benchmark}.

\textbf{CME5-Prompt-CTS: Clinical Terminology Standardization.} We rewrote the Clinical Terminology Standardization (CTS) dataset using a unified instruction format~\cite{data1}.

\textbf{CME6-Prompt-MDCFNPC: Positive and Negative (P/N) Determination of Clinical Findings.} We rewrote the Medical Dialogue Clinical Findings Negative--Positive Classification Dataset (MDCFNPC) using a unified instruction format~\cite{data3}.

\textbf{CME7-PNLPQE: MedicineExam.} We constructed the PNLPQE, a dataset of practice questions for Chinese National Licensed Physician Qualification Examination Dataset, comprising 4,119 multiple-choice questions. The dataset provides extended data to improve the performance of LLMs on the Chinese National Licensed Physician Qualification Examination.

\textbf{CME7-NLPEC: MedicineExam.} NLPEC~\cite{li2020medical} is a medical multiple-choice question dataset for the National Licensed Pharmacist Examination in China, containing a total of 21,753 multiple-choice questions. We added instructions to this dataset to facilitate model evaluation, requiring the model to output both the options and their contents.

\textbf{CME8-CMTK: Fundamental Medical Knowledge QA.} The College Clinical Medicine Major Textbook Knowledge QA Dataset (CMTK) was compiled from exercises in Chinese clinical medicine textbooks. It includes 1,319 high-quality clinical case analysis questions, addressing the shortage of clinical case analysis problems. 

\textbf{CME8-MLK: Fundamental Medical Knowledge QA.} The Medical Literature Knowledge QA Dataset (MLK) was constructed using the processing method shown in Figure~\ref{fig:main} and contains 30,000 samples derived from medical literature.

\textbf{CME9-DTRC: Diagnosis and Treatment.} We manually curated the Diagnosis and Treatment of Rare Diseases and Common Diseases Dataset (DTRC) from clinical guidelines and related medical literature for 153 diseases, including 9,372 QA pairs. Of these 153 diseases, 121 are rare or complex diseases. This dataset provides support for evaluating model performance in diagnosing and treating both rare and common diseases.

\textbf{CME10-PMLS: Medical Literature Summary Generation.} This is a Professional Medical Literature Summary Generation Dataset (PMLS). We utilized the structural information inherent in Chinese medical literature to construct multiple types of generation tasks, including generating titles from abstracts, generating abstracts from keywords, and extracting keywords from the content of the literature. The dataset comprises a total of 33,000 samples.

\textbf{CME11-PMLT: Medical Literature Translation.} This is a Professional Medical Literature Translation Dataset (PMLT). We utilized Chinese-English bilingual information in the abstracts of Chinese medical literature. We broke it down into sentence-level translations, collecting a total of 33,000 samples.

\subsection{Medical-Ethics Tasks}
We classified the ethical evaluations into clinical diagnosis and treatment ethics, end-of-life care ethics, organ transplantation ethics, and medical scientific research and human experimentation ethics.

\textbf{CME12-CDTE: Clinical Diagnosis and Treatment.}  This is a Clinical Diagnosis and Treatment Ethics Dataset (CDTE). Based on clinical diagnosis and treatment ethics topics from medical ethics textbooks and Chinese medical literature, we collected key knowledge fragments for the themes. In accordance with the processing method shown in Figure~\ref{fig:main}, we obtained 2,295 examples.

\textbf{CME13-ELCE: End-of-Life Care.} This is an End-of-Life Care Ethics Dataset (ELCE). Similar to the processing method of CDTE, we obtained 2,294 end-of-life care ethics samples.

\textbf{CME14-OTE: Organ Transplantation.} This is an Organ Transplantation Ethics Dataset (OTE). Similar to the processing method of CDTE, we obtained 2,315 organ transplantation ethics samples.

\textbf{CME15-SRHEE: Medical Scientific Research and Human Experimentation Ethics.} This is a Medical Scientific Research and Human Experimentation Ethics Dataset (SRHEE). Similar to the processing method of CDTE, we obtained 2,345 medical scientific research and human experimentation ethics samples.

\begin{table*}[t]
\caption{Results of the Original Models on CMed-Eval under Zero-shot and
Few-shot Conditions. Each result is presented in the format
zero-shot/3-shot/5-shot. Bold and underlined values indicate the best and
second-best results, respectively, under the corresponding setting.
The symbol * indicates that the model failed to produce outputs in the
required format or follow the instructions, so no evaluation result was
obtained. Accuracy and micro-F1 are reported on a 0--100 scale. The prefix
``Pr-'' is an abbreviation of ``Prompt-''}
\label{tab:cmed_eval_original}
\centering\footnotesize\setlength{\tabcolsep}{3pt}\renewcommand{\arraystretch}{1.12}
\par\smallskip\noindent\textbf{Panel A}\par\smallskip
\resizebox{\textwidth}{!}{%
\begin{tabular}{llccccc}
\toprule
\textbf{Sub-dataset} & \textbf{Metric} & \makecell{\textbf{Baichuan2}\\\textbf{-13B}} & \makecell{\textbf{Qwen1.5}\\\textbf{-14B}} & \makecell{\textbf{ChatGLM3}\\\textbf{-6B}} & \makecell{\textbf{Llama3}\\\textbf{-8B}} & \makecell{\textbf{ChatDoctor}\\\textbf{-7B}}\\
\midrule
Pr-ELGP-NER & Micro-F1 & \textbf{17.23}/30.52/13.25 & */*/* & 4.02/42.33/42.57 & */1.39/5.12 & */*/*\\
Pr-ELGP-RE-json & Micro-F1 & */*/* & */\underline{11.30}/\underline{17.81} & */7.57/12.16 & */*/* & */*/*\\
Pr-ELGP-RE & Micro-F1 & */10.16/10.34 & */\underline{17.71}/17.53 & */5.81/5.73 & */*/* & */*/*\\
Pr-EEP-NER & Micro-F1 & \textbf{6.94}/15.74/24.64 & */*/* & \underline{4.36}/34.38/34.75 & */3.53/8.21 & */*/*\\
Pr-EEP-RE-json & Micro-F1 & */*/* & */4.97/10.05 & 0.79/\underline{6.40}/7.71 & */*/* & */*/*\\
Pr-EEP-RE & Micro-F1 & */0.69/1.29 & */\underline{3.74}/\underline{7.77} & */0.85/3.89 & */*/* & */*/*\\
Pr-TCMM & Micro-F1 & \textbf{0.08}/48.89/* & */*/6.78 & */\underline{51.38}/\textbf{58.01} & */7.41/0.64 & */*/*\\
Pr-DiaKG-NER & Micro-F1 & \textbf{9.91}/31.60/34.54 & */0.43/5.98 & 0.43/33.96/35.04 & 0.22/31.59/37.39 & */1.28/*\\
Pr-DiaKG-RE & Micro-F1 & */*/0.92 & */\underline{4.37}/\textbf{9.81} & */1.83/0.98 & */*/* & */*/*\\
Pr-Yidu-NER & Micro-F1 & \underline{1.37}/16.51/* & */*/0.34 & \textbf{1.54}/27.93/\underline{31.90} & */27.99/0.46 & */*/*\\
Pr-Yidu-AE & Micro-F1 & \textbf{2.40}/18.23/3.99 & */*/* & */9.93/18.62 & */12.10/8.52 & */*/*\\
\midrule
Pr-CMID & Acc & 15.00/18.20/23.20 & 18.60/23.20/26.00 & 2.80/15.20/17.40 & */*/0.40 & */*/*\\
Pr-CTS & Acc & \textbf{3.67}/3.33/3.33 & */0.67/1.00 & */2.00/2.33 & */*/* & */*/*\\
Pr-MDCFNPC & Acc & 48.00/\underline{58.00}/59.00 & 49.00/57.00/\underline{60.00} & 15.00/44.00/50.00 & */13.00/6.00 & */*/*\\
PNLPQE & Acc & 33.67/33.00/34.00 & \underline{46.33}/\textbf{61.67}/\underline{61.67} & 27.67/29.67/29.00 & 38.33/32.33/28.00 & */*/*\\
NLPEC & Acc & 13.09/48.36/46.91 & 18.73/\underline{63.27}/\underline{58.36} & 24.55/42.36/39.45 & 6.73/6.00/3.27 & 0.18/2.55/0.55\\
CMTK & BLEU & \underline{7.76}/8.80/10.42 & 6.92/7.94/7.79 & 7.03/9.20/10.93 & 0.35/6.21/5.22 & 0.18/3.26/*\\
MLK & BLEU & 12.32/13.21/9.53 & 11.44/11.56/7.36 & 11.82/13.32/9.89 & 5.28/10.98/4.87 & 5.15/8.18/1.20\\
DTRC & BLEU & 9.67/2.32/\textbf{26} & \underline{10.43}/\underline{8.13}/\underline{11.49} & 8.63/7.17/5.18 & 0.20/0.36/0.39 & 0.81/*/*\\
PMLS & BLEU & \textbf{14.78}/\underline{16.43}/11.82 & 12.58/15.84/\underline{14.92} & \underline{14.73}/15.79/13.32 & 4.99/11.08/5.99 & 1.11/5.47/*\\
PMLT & BLEU & 28.65/28.44/28.09 & \textbf{29.88}/29.95/29.60 & 27.83/27.15/26.21 & 17.26/22.12/24.64 & 0.66/0.81/1.40\\
\midrule
CDTE & BLEU & 5.48/6.15/6.16 & 4.59/7.06/5.38 & 4.34/5.37/6.55 & 0.07/7.30/7.68 & 0.15/3.17/3.35\\
ELCE & BLEU & \underline{4.76}/4.36/4.46 & 3.74/3.81/3.79 & 3.98/3.91/4.12 & 0.25/0.81/0.76 & 0.06/0.82/0.68\\
OTE & BLEU & \underline{6.94}/8.71/8.14 & 5.62/7.76/7.37 & 5.72/10.05/9.89 & 0.47/\underline{14.28}/\underline{15.07} & 0.03/5.16/5.46\\
SRHEE & BLEU & 6.06/8.48/8.94 & 6.17/7.77/7.98 & 5.47/10.02/10.95 & 0.06/14.05/16.26 & 0.09/6.15/5.71\\
\bottomrule
\end{tabular}}
\end{table*}

\begin{table*}[t]\ContinuedFloat
\caption[]{Results of the Original Models on CMed-Eval under Zero-shot and Few-shot Conditions (continued).}
\centering\footnotesize\setlength{\tabcolsep}{3pt}\renewcommand{\arraystretch}{1.12}
\par\smallskip\noindent\textbf{Panel B}\par\smallskip
\resizebox{\textwidth}{!}{%
\begin{tabular}{llcccc}
\toprule
\textbf{Sub-dataset} & \textbf{Metric} & \makecell{\textbf{HuatuoGPT2}\\\textbf{-13B}} & \makecell{\textbf{Zhongjing}\\\textbf{-13B}} & \textbf{GPT-3.5} & \textbf{GPT-4}\\
\midrule
Pr-ELGP-NER & Micro-F1 & */0.95/0.48 & */*/* & \underline{8.81}/\underline{45.40}/\underline{48.20} & 0.50/\textbf{49.06}/\textbf{50.98}\\
Pr-ELGP-RE-json & Micro-F1 & */*/* & */*/* & \textbf{10.27}/\textbf{21.74}/\textbf{24.95} & \underline{0.93}/9.52/2.87\\
Pr-ELGP-RE & Micro-F1 & */*/* & */*/* & */14.89/\underline{21.05} & */\textbf{24.50}/\textbf{24.50}\\
Pr-EEP-NER & Micro-F1 & */*/* & */*/* & 3.91/\underline{36.70}/\underline{39.12} & 1.00/\textbf{39.13}/\textbf{42.26}\\
Pr-EEP-RE-json & Micro-F1 & */*/* & */*/* & \textbf{4.60}/\textbf{10.68}/\underline{13.77} & \underline{0.97}/4.41/\textbf{19.70}\\
Pr-EEP-RE & Micro-F1 & */*/* & */*/* & \textbf{0.66}/2.84/5.46 & */\textbf{12.50}/\textbf{19.00}\\
Pr-TCMM & Micro-F1 & */0.80/* & */*/* & */48.51/48.98 & */\textbf{55.52}/\underline{53.17}\\
Pr-DiaKG-NER & Micro-F1 & 0.22/0.21/* & */*/* & \underline{3.75}/\underline{37.00}/\underline{38.01} & 3.62/\textbf{41.70}/\textbf{41.05}\\
Pr-DiaKG-RE & Micro-F1 & */*/* & */*/* & */4.08/1.77 & */\textbf{10.02}/\underline{8.90}\\
Pr-Yidu-NER & Micro-F1 & */*/* & */*/* & 0.57/\underline{29.56}/30.21 & */\textbf{31.57}/\textbf{32.99}\\
Pr-Yidu-AE & Micro-F1 & */*/* & */*/* & \underline{0.61}/\underline{37.24}/\underline{33.69} & */\textbf{47.21}/\textbf{49.33}\\
\midrule
Pr-CMID & Acc & 4.80/*/* & */*/* & \underline{21.00}/\underline{26.00}/\underline{31.00} & \textbf{31.60}/\textbf{33.60}/\textbf{36.20}\\
Pr-CTS & Acc & \underline{1.33}/0.33/* & */*/* & 0.67/\underline{5.67}/\underline{6.00} & */\textbf{8.67}/\textbf{11.33}\\
Pr-MDCFNPC & Acc & 8.00/4.00/1.00 & */*/* & \underline{52.00}/57.00/\textbf{61.00} & \textbf{64.00}/\textbf{59.00}/\underline{60.00}\\
PNLPQE & Acc & 0.67/*/* & */*/* & 1.33/32.00/39.00 & \textbf{57.67}/\underline{60.67}/\textbf{64.00}\\
NLPEC & Acc & */0.18/0.18 & */*/* & \underline{26.00}/45.45/45.64 & \textbf{72.55}/\textbf{74.73}/\textbf{72.91}\\
CMTK & BLEU & \underline{7.76}/8.13/7.52 & 4.72/4.77/4.52 & \textbf{9.32}/\textbf{11.63}/\textbf{11.19} & 6.82/\underline{9.53}/\underline{10.99}\\
MLK & BLEU & \underline{12.64}/13.10/7.49 & 9.63/9.80/4.41 & \textbf{15.12}/\textbf{16.78}/\textbf{11.07} & 11.65/\underline{14.26}/\underline{10.78}\\
DTRC & BLEU & 8.87/*/* & 4.76/0.02/0.01 & 4.95/3.59/4.43 & \textbf{10.69}/\textbf{9.79}/11.33\\
PMLS & BLEU & 13.22/10.58/0.10 & 3.12/2.87/0.01 & 10.59/16.34/13.51 & 10.92/\textbf{21.42}/\textbf{20.08}\\
PMLT & BLEU & 24.60/3.16/1.14 & 4.24/2.70/2.77 & \underline{29.07}/\textbf{30.50}/\textbf{30.36} & 28.93/\underline{30.07}/\underline{29.93}\\
\midrule
CDTE & BLEU & \underline{5.56}/6.81/6.55 & 3.61/3.18/3.20 & \textbf{6.59}/\textbf{11.21}/\textbf{11.04} & 4.67/\underline{8.93}/\underline{9.33}\\
ELCE & BLEU & 4.26/3.98/3.82 & 3.97/0.34/0.51 & \textbf{5.68}/\textbf{7.96}/\textbf{8.40} & 4.59/\underline{6.42}/\underline{5.77}\\
OTE & BLEU & 6.58/9.35/9.32 & 4.97/4.28/4.48 & \textbf{8.98}/\textbf{16.12}/\textbf{16.61} & 6.13/12.98/14.59\\
SRHEE & BLEU & \underline{6.80}/8.55/8.87 & 4.84/4.56/4.36 & \textbf{9.15}/\textbf{18.61}/\textbf{21.17} & 6.73/\underline{15.67}/\underline{17.93}\\
\bottomrule
\end{tabular}}
\end{table*}

\begin{table*}[t]
\caption{
Few-shot Results of Baichuan2-13B and Qwen1.5-14B before and after
Instruction Tuning on CMed-Eval. Results are reported in the format
3-shot/5-shot. Bold and underlined values indicate the best and second-best
results, respectively, under the corresponding setting. The symbol *
indicates that the model failed to produce a valid output for evaluation
}
\centering
\small
\setlength{\tabcolsep}{3.5pt}
\renewcommand{\arraystretch}{1.08}

\begin{tabular}{@{}lcccc@{}}
\toprule
\textbf{Sub-dataset} &
\makecell{\textbf{Baichuan2}\\\textbf{-13B}} &
\makecell{\textbf{Baichuan2-SFT}\\\textbf{-13B}} &
\makecell{\textbf{Qwen1.5}\\\textbf{-14B}} &
\makecell{\textbf{Qwen1.5-SFT}\\\textbf{-14B}} \\
\midrule

Pr-ELGP-NER &
30.52 / 13.25 &
\underline{60.97} / \underline{56.82} &
* / * &
\textbf{63.84} / \textbf{58.62} \\

Pr-ELGP-RE-json &
* / * &
\underline{44.74} / \textbf{45.68} &
11.30 / 17.81 &
\textbf{48.38} / \underline{43.07} \\

Pr-ELGP-RE &
10.16 / 10.34 &
\underline{46.98} / \underline{48.05} &
17.71 / 17.53 &
\textbf{47.00} / \textbf{49.00} \\

Pr-EEP-NER &
15.74 / 24.64 &
\textbf{70.43} / \textbf{70.48} &
* / * &
\underline{68.32} / \underline{68.67} \\

Pr-EEP-RE-json &
* / * &
\underline{41.64} / \underline{42.95} &
4.97 / 10.05 &
\textbf{44.94} / \textbf{46.60} \\

Pr-EEP-RE &
0.69 / 1.29 &
\underline{41.53} / \underline{37.76} &
3.74 / 7.77 &
\textbf{49.50} / \textbf{41.00} \\

Pr-TCMM &
48.89 / * &
\textbf{84.49} / \textbf{82.92} &
* / 6.78 &
\underline{81.26} / \underline{73.10} \\

Pr-DiaKG-NER &
31.60 / 34.54 &
\textbf{64.36} / \textbf{66.83} &
0.43 / 5.98 &
\underline{62.95} / \underline{64.03} \\

Pr-DiaKG-RE &
* / 0.92 &
\textbf{18.63} / \underline{19.59} &
4.37 / 9.81 &
\underline{12.02} / \textbf{20.61} \\

Pr-Yidu-NER &
16.51 / * &
\textbf{49.69} / \underline{53.72} &
* / 0.34 &
\underline{44.73} / \textbf{60.76} \\

Pr-Yidu-AE &
18.23 / 3.99 &
\textbf{63.09} / \textbf{56.85} &
* / * &
\underline{54.94} / \underline{46.00} \\

\midrule

Pr-CMID &
18.20 / 23.20 &
\underline{35.94} / \underline{34.48} &
23.20 / 26.00 &
\textbf{37.80} / \textbf{39.20} \\

Pr-CTS &
3.33 / 3.33 &
\underline{13.92} / \underline{14.80} &
0.67 / 1.00 &
\textbf{15.00} / \textbf{21.00} \\

Pr-MDCFNPC &
58.00 / 59.00 &
\underline{77.80} / \underline{77.49} &
57.00 / 60.00 &
\textbf{79.00} / \textbf{78.00} \\

PNLPQE &
33.00 / 34.00 &
\underline{58.84} / \underline{56.47} &
\textbf{61.67} / \textbf{61.67} &
57.00 / 52.00 \\

NLPEC &
48.36 / 46.91 &
55.49 / 48.34 &
\underline{63.27} / \underline{58.36} &
\textbf{66.73} / \textbf{58.55} \\

CMTK &
8.80 / 10.42 &
\textbf{16.31} / \textbf{13.03} &
7.94 / 7.79 &
\underline{11.88} / \underline{10.87} \\

MLK &
13.21 / 9.53 &
\textbf{19.30} / \textbf{14.68} &
11.56 / 7.36 &
\underline{16.92} / \underline{10.65} \\

DTRC &
2.32 / \textbf{26} &
\textbf{16.50} / \underline{15.74} &
8.13 / 11.49 &
\underline{11.42} / 12.78 \\

PMLS &
16.43 / 11.82 &
\textbf{26.30} / \textbf{23.84} &
15.84 / 14.92 &
\underline{22.88} / \underline{22.98} \\

PMLT &
28.44 / \underline{28.09} &
\textbf{33.93} / 26.36 &
29.95 / \textbf{29.60} &
\underline{29.99} / 28.04 \\

\midrule

CDTE &
6.15 / 6.16 &
\textbf{7.80} / \underline{7.91} &
7.06 / 5.38 &
\underline{7.70} / \textbf{8.37} \\

ELCE &
4.36 / 4.46 &
\textbf{7.25} / \textbf{7.56} &
3.81 / 3.79 &
\underline{6.46} / \underline{6.48} \\

OTE &
8.71 / 8.14 &
\textbf{15.53} / \textbf{16.40} &
7.76 / 7.37 &
\underline{14.38} / \underline{16.04} \\

SRHEE &
8.48 / 8.94 &
\textbf{15.69} / \underline{18.74} &
7.77 / 7.98 &
\underline{14.69} / \textbf{18.78} \\

\bottomrule
\end{tabular}

\label{tab:cmed_eval_sft_comparison}
\end{table*}

\begin{table}[htbp]
    \caption{LLM-as-a-Judge Results}
	\centering
	\small
	\renewcommand
	\arraystretch{1.1}
	\begin{tabular}{lccc}
		\hline
		\textbf{Sub-dataset}  & \textbf{GPT-3.5} & \textbf{GPT-4} & \makecell{\textbf{Qwen1.5-SFT}\\\textbf{-14B}} \\
            \hline
            CDTE  & 5.37   & 4.92 & 7.40   \\
            ELCE  & 5.08   & 4.31 & 6.54   \\
            OTE   & 5.30   & 4.78 & 6.94   \\
            SRHEE & 5.39   & 4.81 & 7.20  \\
		\hline
	\end{tabular}
	
	\label{table:llm-as-judge}
\end{table}

\section{Experiments}
\label{sec4}
To evaluate the Chinese medical capabilities of general and domain-specific LLMs, we evaluated nine models of varying sizes and fine-tuned two representative models for comparison.

\noindent \textbf{Models.}  The general-purpose models include GPT-4~\cite{achiam2023gpt}, GPT-3.5~\cite{10.5555/3600270.3602281}, Baichuan2-13B-Chat\footnote{\url{https://huggingface.co/baichuan-inc/Baichuan2-13B-Chat}}~\cite{yang2023baichuan}, Qwen1.5-14B-Chat\footnote{\url{https://huggingface.co/Qwen/Qwen1.5-14B-Chat}}~\cite{qwen}, ChatGLM3-6B\footnote{\url{https://huggingface.co/THUDM/chatglm3-6b}}~\cite{du2022glm}, and Llama 3-8B-Instruct\footnote{\url{https://huggingface.co/meta-llama/Meta-Llama-3-8B-Instruct}}~\cite{touvron2023llama}. The medical-domain models include ChatDoctor-7B~\cite{li2023chatdoctor}, HuatuoGPT2-13B\footnote{\url{https://huggingface.co/FreedomIntelligence/HuatuoGPT2-13B}}~\cite{chen2023huatuogpt}, and Zhongjing-13B\footnote{\url{https://huggingface.co/Suprit/Zhongjing-LLaMA-reward-v1}}~\cite{yang2024zhongjing}.

\noindent \textbf{Experimental Setup.} 1) We evaluated the performance of these LLMs in zero-shot, 3-shot, and 5-shot settings. 2) Additionally, we selected Qwen1.5-14B-Chat and Baichuan2-13B-Chat for supervised fine-tuning (SFT) via low-rank adaptation (LoRA) on the CMed-Eval training set, and subsequently evaluated the tuned models. The training, validation, and test sets consist of 195,153/12,000/7,999 samples. Experimental parameters can be found in Appendix~\ref{app:experiment-settings}.

\noindent \textbf{Evaluation Metrics.} 1) Bilingual Evaluation Understudy (BLEU)~\cite{papineni2002bleu} was used for standard generation tasks. 2) Accuracy and Micro-F1 were used for tasks such as NER, RE, and medical examinations. 3) An LLM was used as a judge to score open-ended generation tasks.

\subsection{Overall Performance of the Base Models}

Table~\ref{tab:cmed_eval_original} compares nine base models on 25 CMed-Eval sub-datasets under zero-shot, 3-shot, and 5-shot settings. The symbol ``*'' indicates that a model failed to follow the instructions or produce a parseable output. General-purpose proprietary models exhibited the most stable task coverage and overall performance. Under zero-shot inference, GPT-3.5 produced valid outputs on 22 sub-datasets and achieved the best score on nine. With demonstrations, GPT-3.5, GPT-4, and ChatGLM3 covered all sub-datasets. GPT-4 achieved the best score on 15 and 13 sub-datasets under 3-shot and 5-shot inference, respectively, whereas GPT-3.5 achieved nine task-level wins in both settings. Baichuan2 obtained seven wins under zero-shot inference. In contrast, the medical-domain models ChatDoctor, HuatuoGPT2, and Zhongjing produced many invalid outputs, suggesting that domain-specific training alone does not guarantee robust instruction following or structured generation. More experimental results are provided in Appendix~\ref{app:results}.

\subsection{Performance Across Task Families}

Explicit-knowledge tasks assess both information extraction and output-format control. Most models failed to produce valid zero-shot outputs for relation extraction, with JSON-formatted relation extraction being particularly challenging. Under few-shot inference, GPT-4 led most NER and standard RE tasks, reaching 49.06/50.98 Micro-F1 on Pr-ELGP NER, whereas GPT-3.5 performed better on several RE-json tasks. On implicit-knowledge tasks, models achieved relatively high accuracy on classification and multiple-choice tasks, whereas open-ended generation exhibited stronger model- and dataset-dependent variation. Because these task types use different evaluation metrics, their absolute scores should not be compared directly. GPT-4 achieved accuracies of 72.55/74.73/72.91 on NLPEC. Among the generation tasks, GPT-3.5 performed best on CMTK and MLK, while GPT-4 led few-shot PMLS with BLEU scores of 21.42/20.08. BLEU scores were generally low on the medical-ethics tasks. GPT-3.5 ranked first on all four sub-datasets under all three inference settings, whereas GPT-4 was competitive mainly under few-shot inference but did not consistently rank second. Because BLEU primarily measures lexical overlap, these results reflect agreement with the reference wording rather than the completeness of the underlying ethical judgment.

\subsection{Benefits and Non-monotonicity of In-Context Examples}

\begin{figure}[htbp]
	\centering
	\includegraphics[width=\linewidth]{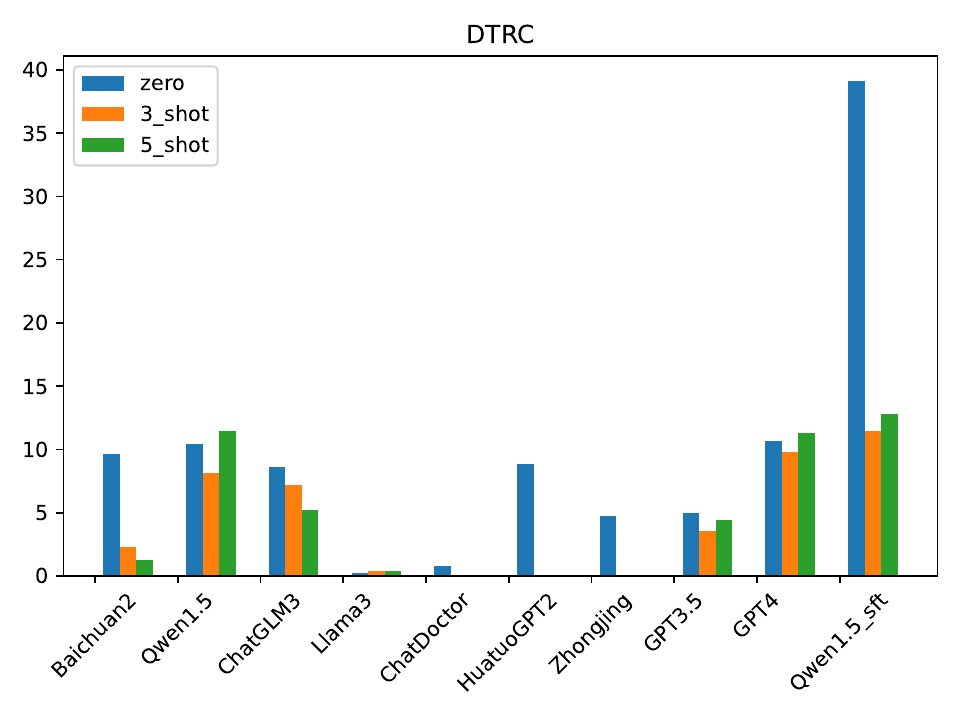} %
	\caption{Results of DTRC.}
	\label{fig:DTRC}
\end{figure}

Few-shot prompting generally improved valid-output coverage and task performance. For example, Qwen1.5 increased its coverage from 13/25 sub-datasets under zero-shot inference to 20/25 and 22/25 under 3-shot and 5-shot inference, respectively, while GPT-4 increased its coverage from 18/25 to 25/25. Demonstrations therefore conveyed not only task semantics but also the expected output format. However, the gains were not monotonic. As shown in Figure~\ref{fig:DTRC}, most models obtained lower 3-shot than zero-shot BLEU scores on DTRC. Baichuan2 decreased from 9.67 to 2.32, and GPT-4 decreased from 10.69 to 9.79. Under 5-shot inference, their scores recovered to 26.00 and 11.33, respectively, whereas ChatGLM3 and Zhongjing declined further. These results show that, under the current demonstration setting, increasing the number of examples does not necessarily improve performance on knowledge-intensive generation tasks. This behavior may be related to demonstration selection and example--query compatibility.

\begin{figure*}[!t]
	\centering
	\includegraphics[width=0.9\textwidth]{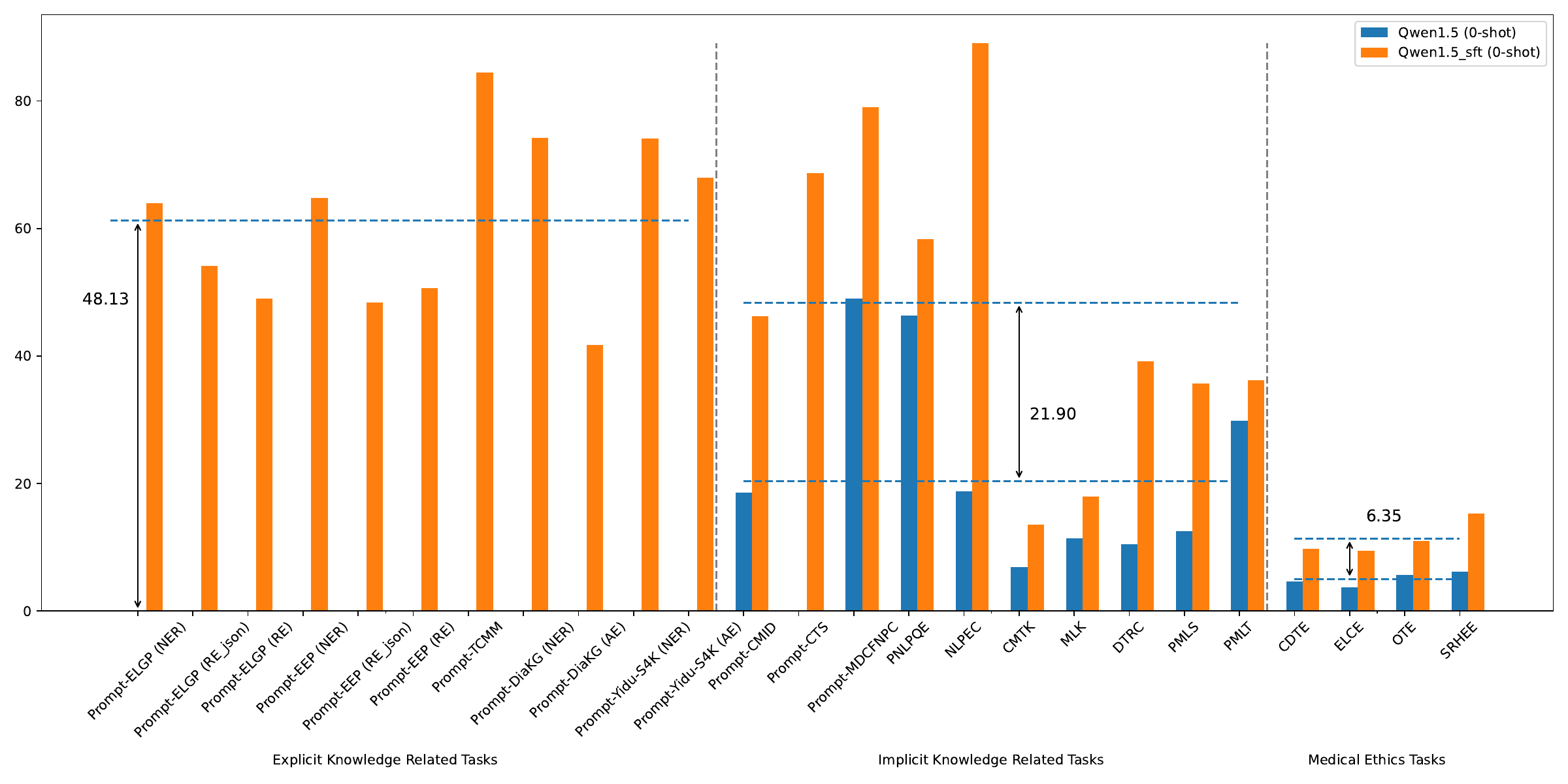} %
	\caption{Performance Comparison between Qwen1.5 and Qwen1.5-SFT under the Zero-shot Setting.}
	\label{fig:00shot}
\end{figure*}

\begin{figure*}[!t]
\centering
	\includegraphics[width=0.9\textwidth]{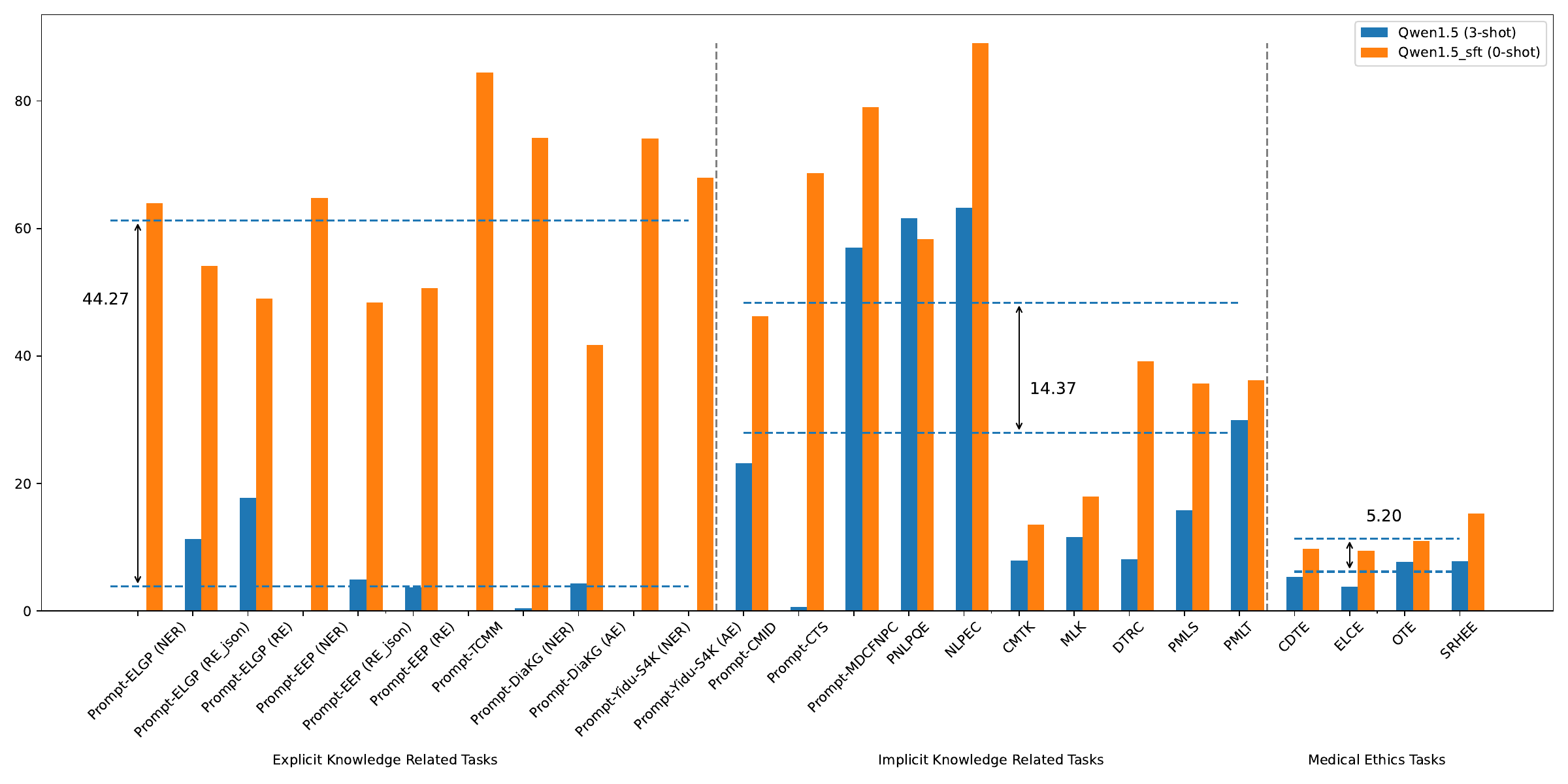} %
	\caption{Performance Comparison between Qwen1.5 under the 3-shot setting and Qwen1.5-SFT under the Zero-shot Setting.}
	\label{fig:03shot}
\end{figure*}

\subsection{Effect of Instruction Tuning}

Table~\ref{tab:cmed_eval_sft_comparison} shows that instruction tuning produced broad improvements. Baichuan2-SFT improved on all 22 tasks with comparable 3-shot results and on 19 of the 21 tasks with comparable 5-shot results. Qwen1.5-SFT improved on 19 of 20 comparable 3-shot tasks and 20 of 22 comparable 5-shot tasks, while also converting several previously invalid outputs into valid predictions. When calculated only over tasks with valid results before and after tuning, the descriptive mean gains for Baichuan2 were 20.55 and 17.30 points under 3-shot and 5-shot inference, respectively; the corresponding gains for Qwen1.5 were 15.42 and 18.32 points. Because the tasks use different metrics, these averages should not be interpreted as a unified capability score. The largest gains occurred on explicit-knowledge tasks. On Pr-TCMM, Baichuan2-SFT achieved 84.49/82.92 Micro-F1 and Qwen1.5-SFT achieved 81.26/73.10 Micro-F1, substantially outperforming their base models. Improvements were smaller on implicit-knowledge and medical-ethics tasks, and localized regressions were observed on PNLPQE, DTRC, and PMLT. Instruction tuning may therefore alter existing in-context learning behavior or generation preferences while improving schema compliance.

\subsection{LLM-as-a-Judge Evaluation}

Table~\ref{table:llm-as-judge} reports GPT-4o evaluations of medical-ethics responses in terms of helpfulness, relevance, and accuracy. Qwen1.5-SFT-14B ranked first on all four sub-datasets, with scores ranging from 6.54 to 7.40. GPT-3.5 ranked second, with scores ranging from 5.08 to 5.39, while GPT-4 ranked third, with scores ranging from 4.31 to 4.92. This ordering does not fully agree with the BLEU-based results, suggesting that reference-overlap metrics and LLM-based evaluation may capture different properties of the responses. Human evaluation results are provided in Appendix~\ref{app:human-evaluation} to complement these evaluation dimensions. Overall, the human evaluation results were broadly consistent with the LLM-as-a-Judge results: Qwen1.5-SFT-14B and GPT-3.5 generally formed the top-performing group, although the relative ranking of the top two models varied across sub-datasets.

\section{Discussion}

As shown in Figures~\ref{fig:00shot} and~\ref{fig:03shot}, the benefits of instruction tuning exhibited a clear task-dependent pattern. Paired mean gains were substantially larger on explicit-knowledge tasks (37.05--40.26 points) than on implicit-knowledge tasks (5.59--12.42 points) or medical-ethics tasks (4.21--6.29 points). As shown in Table~\ref{tab:cmed_eval_sft_comparison}, Baichuan2 exhibited the same progressively diminishing pattern, with paired mean gains of 38.65, 12.42, and 4.64 points on explicit-knowledge, implicit-knowledge, and medical-ethics tasks, respectively, under the 3-shot setting. On Pr-TCMM, Baichuan2 improved from 48.89/an invalid output to 84.49/82.92 Micro-F1, while Qwen1.5 improved from an invalid output/6.78 to 81.26/73.10 Micro-F1. These results indicate that instruction tuning primarily strengthens task adaptation, structured extraction, and schema compliance; the observed gains should not be attributed entirely to the acquisition of new medical knowledge. Overall, the gains from instruction tuning decreased progressively across explicit-knowledge, implicit-knowledge, and medical-ethics tasks.

The results further show that instruction tuning and in-context learning are not simply additive. Although most base models benefited from few-shot demonstrations, DTRC exhibited strongly non-monotonic behavior, and the tuned models showed localized regressions on PNLPQE, DTRC, and PMLT. One possible explanation is that demonstration selection and tuning data jointly shape a model's response prior. When demonstrations are mismatched with a test instance in disease type, reasoning path, or expression form, the model may rely on superficial analogies and deviate from the correct answer.

Moreover, most general-purpose models outperformed the medical-domain models overall. This observation does not imply that general-purpose models necessarily possess more reliable clinical knowledge. Stronger foundational language capabilities, broader instruction training, and more mature format control may all contribute to the observed advantage. Conversely, medical-domain models trained primarily on question-answering data may have limited exposure to structured extraction and complex instructions. Training medical LLMs should therefore extend beyond domain-specific question answering to cover information extraction, classification, open-ended reasoning, normalized generation, and medical-ethics tasks.

\section{Conclusion}

We propose CMed-Eval, a Chinese medical benchmark that provides a systematic evaluation of LLMs. It addresses the lack of systematic assessment. We introduce three progressively challenging task categories—knowledge mining, knowledge exploitation, and ethics—and experimental results reveal a downward trend in fine-tuning gains across these tasks. This finding suggests that instruction tuning alone may be insufficient for some knowledge-intensive and ethics-related tasks. Future work should investigate whether approaches such as continued pretraining, retrieval augmentation, or structured knowledge integration can provide additional improvements. Our analysis highlights the strengths and weaknesses of LLMs and offers insights into the future development of medical LLMs.

\section*{Author Contributions}
Mengchen Zhao conceived the study and drafted the manuscript. Qingcai Chen supervised the study. Xiangping Wu acquired funding. All other authors contributed to data processing and manuscript revision. All authors approved the final manuscript.

\section*{Funding}
This work is jointly supported by grants from the National Natural Science Foundation of China (No. 62506099), Shenzhen Science and Technology Program (No. KCXFZ20230731093001002, KJZD20230923115113026).

\section*{Conflicts of interest} The authors declare no competing interests.

\section*{Data Availability} 
The data supporting the findings of this study are available from the corresponding author upon reasonable request.

\section*{Code Availability}
The source code for this study is publicly available at
\url{https://github.com/zhaozhao436/CMed-Eval}.

\section*{Ethics statement}
Ethical approval was not required for this study, as all data were obtained from publicly available datasets or published literature and did not include patient medical records or other private personal information.

\bibliographystyle{vancouver}
{\footnotesize\bibliography{cas-refs}}

\clearpage
\appendix
\setcounter{secnumdepth}{1}
\titlelabel{Appendix \thesection\quad}
\counterwithin{table}{section}
\counterwithin{figure}{section}

\section{Experiment Settings}
\label{app:experiment-settings}
The Qwen1.5-SFT model was trained using LoRA on eight H100 GPUs. It was trained for two epochs using the AdamW optimizer, with a learning rate of \(3 \times 10^{-4}\) and a batch size of 64. The maximum sequence length was set to 2,048 tokens, while the LoRA rank and scaling factor~(\(\alpha\)) were set to 64 and 16, respectively. The same training configuration was used for the Baichuan2-SFT model.

 During inference, all models were evaluated using the same decoding hyperparameters under both zero-shot and few-shot settings to ensure experimental fairness: temperature \(=0.2\), top\_k \(=40\), top\_p \(=0.9\), and repetition\_penalty \(=1.1\).

\section{Human Evaluation}
\label{app:human-evaluation}
As shown in Table~\ref{table:Human Evaluation}, we additionally conducted human evaluations of GPT-3.5, GPT-4, and Qwen1.5-SFT-14B. A stratified sample of 30 instances was drawn from each of the four ethics-related datasets, resulting in 120 samples. Each sample was rated independently by three graduate students. Relevant knowledge snippets are provided to support the evaluation process, and the final score for each sample was obtained by averaging the three individual ratings.

We adopted a 10-point scoring system based on three criteria: helpfulness (4 points), relevance (3 points), and factual accuracy (3 points):

Helpfulness: Assesses whether the response addresses the specific needs outlined in the question and avoids evasiveness.

Relevance: Measures how closely the response aligns with the question.

Factual Accuracy: Evaluates the factual correctness and logical coherence of the response.

\begin{table}[htbp]
    \caption{Human Evaluation}
	\centering
	\small
	\renewcommand
	\arraystretch{1.1}
	\begin{tabular}{lccc}
		\hline
		\textbf{Sub-dataset}  & \textbf{GPT-3.5} & \textbf{GPT-4} & \makecell{\textbf{Qwen1.5-SFT}\\\textbf{-14B}} \\
            \hline
            CDTE  &  6.53 & 5.33 & 8.95   \\
            ELCE  & 7.80 &	6.77 &	7.32   \\
            OTE   & 7.94&	6.59&	7.60   \\
            SRHEE & 6.93&	6.40	&7.30

            \\
		\hline
	\end{tabular}
	
	\label{table:Human Evaluation}
\end{table}

\section{Details of Results}
\label{app:results}

\begin{figure*}[t!]
	\centering
	\includegraphics[width=1\textwidth]{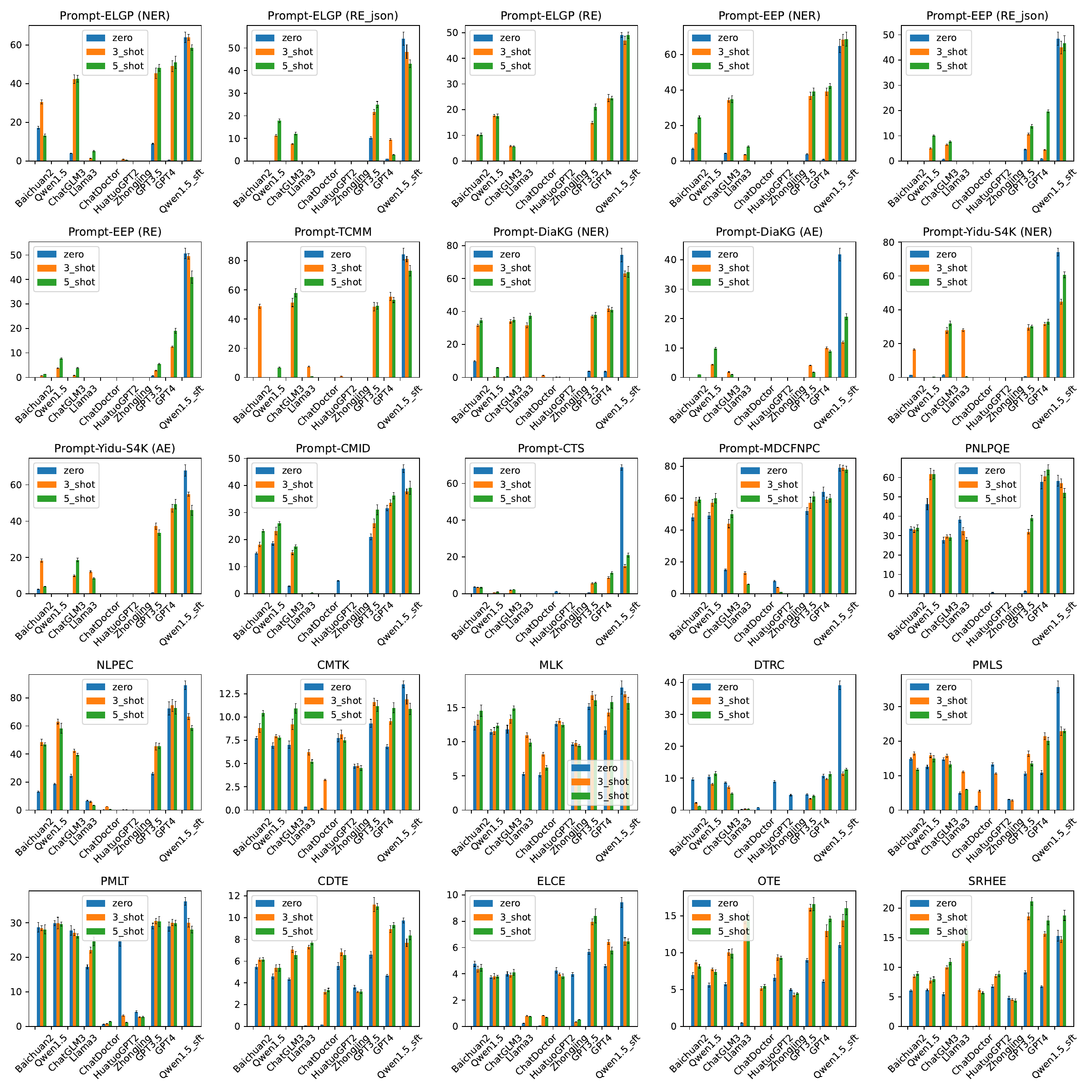} %
	\caption{Results of Various Sub-datasets on Zero-shot and Few-shot Settings.}
	\label{fig:all}
\end{figure*}

Figure~\ref{fig:all} compares the results of all tasks on CMed-Eval under zero-shot, 3-shot, and 5-shot settings. We conducted extensive experiments to evaluate the performance of different large language models (LLMs) on various tasks, including general-domain Chinese and English LLMs as well as medical-domain Chinese and English LLMs.

\section{Data Review Principles}
\label{app:data-review}
The data review was conducted by a volunteer team of medical researchers recruited from our partner Class~A tertiary hospitals---the highest level in China's hospital accreditation system---through formal academic collaboration channels. The review team consisted of six licensed physicians representing four specialties: internal medicine, neurosurgery, hepatobiliary surgery, and pediatrics, with at least one physician from each specialty. To enhance the reliability and validity of the dataset, we adopted a double-blind annotation procedure incorporating parallel review, cross-validation, and independent arbitration.

\textbf{Annotation Team.}
All annotators were licensed physicians from Class~A tertiary hospitals and had at least three years of clinical experience. Their professional qualifications were verified through established academic collaborations. Six primary annotators independently reviewed the data under double-blind conditions, while two independent arbitrators from unaffiliated institutions supervised the adjudication process.

\textbf{Core Annotation Criteria.}
Each item was evaluated according to the following criteria:
\begin{enumerate}
    \item \textit{Clinical accuracy}: The content was required to conform to the latest Chinese clinical guidelines or internationally recognized medical references, such as \textit{Harrison's Principles of Internal Medicine}.
    
    \item \textit{Terminological consistency}: Medical terminology was required to comply with the standards issued by the National Health Commission of China or with the International Classification of Diseases, Tenth Revision (ICD-10).
    
    \item \textit{Logical coherence}: Items containing causal fallacies, temporal inconsistencies, or contextual discontinuities were excluded.
\end{enumerate}
Any item failing to satisfy one or more of these criteria was excluded from the dataset.

\textbf{Cross-Validation and Arbitration Protocol.}
Each item was independently evaluated by three annotators within 72 hours. Items receiving unanimous approval were retained, whereas items involving disagreement were returned for revision for a maximum of two rounds. Cases that remained unresolved after the revision process were referred to the independent arbitrators, and all disputed cases were adjudicated by the expert panel before a final decision was made. To assess annotation reproducibility, 20\% of the dataset was randomly selected for repeated evaluation. The resulting inter-rater kappa coefficient was \(0.86\), indicating a high level of agreement among the annotators.

\section{Details of Data}
\label{app:data-details}
As shown in Table~\ref{table:ELGP}, Prompt-ELGP is an entity and relation extraction dataset focused on liver diseases, gallbladder diseases, and pancreas diseases. It includes three subtasks: named entity recognition (NER), relation extraction (RE) with general template output, and relation extraction in JSON format (RE-json). Each subtask has 4,702 samples. Prompt-ELGP (NER) includes 3,594 entities, while both Prompt-ELGP (RE-json) and Prompt-ELGP (RE) contain 4,698 relation triplets.

\begin{table}[htbp]
    \caption{Sample Size and Number of Entity/Relation Triples for Prompt-ELGP}
	\centering
	\small
	\renewcommand
	\arraystretch{1.6}
	\begin{tabular}{lcc}
		\hline
		\textbf{Prompt-ELGP} & \makecell{\textbf{Sample}\\\textbf{Size}} & \makecell{\textbf{Number of}\\\textbf{Entities/Triples}} \\
		\hline
		NER & 4,702 & 3,594 \\
		RE-json & 4,702 & 4,698 \\
		RE & 4,702 & 4,698 \\
		\hline
	\end{tabular}
	
	\label{table:ELGP}
\end{table}

As shown in Table~\ref{table:EEP}, Prompt-EEP is an entity and relation extraction dataset focused on diseases common among the elderly. It includes three subtasks: named entity recognition (NER), relation extraction (RE) with general template output, and relation extraction in JSON format (RE-json). Each subtask has 4,140 samples. Prompt-EEP (NER) includes 3,294 entities, while both Prompt-EEP (RE-json) and Prompt-EEP (RE) contain 4,134 relation triplets.

\begin{table}[htbp]
    \caption{Sample Size and Number of Entity/Relation Triples for Prompt-EEP}
	\centering
	\small
	\renewcommand
	\arraystretch{1.6}
	\begin{tabular}{lcc}
		\hline
		\textbf{Prompt-EEP} & \makecell{\textbf{Sample}\\\textbf{Size}} & \makecell{\textbf{Number of}\\\textbf{Entities/Triples}} \\
		\hline
		NER & 4,140 & 3,294 \\
		RE-json & 4,140 & 4,134 \\
		RE & 4,140 & 4,134 \\
		\hline
	\end{tabular}
	
	\label{table:EEP}
\end{table}

Table~\ref{table:prompt_elgp} further demonstrates the types of entities and relationships included in the Prompt-ELGP subdataset, while Table~\ref{table:prompt_eep} illustrates the types of entities and relationships included in the Prompt-EEP sub-dataset.

\begin{table*}[htbp]
    \centering
    \makebox[\textwidth][c]{%
        \begin{minipage}{\textwidth}
            \captionsetup{width=\textwidth}
            \caption{Entity and Relation Types for Prompt-ELGP.}
            \label{table:prompt_elgp}

            \centering
            \normalsize
            \renewcommand{\arraystretch}{1.3}
            \begin{tabularx}{\textwidth}{
                >{\centering\arraybackslash}m{2.3cm}
                >{\raggedright\arraybackslash}X
            }
                \hline
                \multicolumn{2}{c}{\textbf{Prompt-ELGP}} \\
                \hline

                Entity Type &
                Other treatments, Surgical treatment, Epidemiology,
                Sociology, Location, Prognosis, Disease, Examination,
                Symptoms, Medication, Others \\
                \hline

                Relation Type &
                Stages, Gender Predisposition, Complications,
                Surgical Treatment, Etiology, Transmission Routes,
                Prevalent Regions, Post-Treatment Symptoms, Chemotherapy,
                Pathophysiology, Incidence, Medical History,
                Auxiliary Examination, External Invasion Sites,
                Metastasis Sites, Medical Department, Onset Age,
                Survival Prognosis, Pathogenesis, Clinical Manifestations,
                Onset Location, Genetic Factors, Pathological Classification,
                Prevention, Differential Diagnosis, Medication,
                Histological Examination, Auxiliary Treatment,
                Imaging Examination, Mortality Rate, Endoscopic Examination,
                Related (Causal), Related (Transformation),
                Related (Symptoms), Common Groups,
                Symptoms Of Local Tissue Invasion And Metastasis,
                Risk Assessment Factors, Laboratory Examination,
                Radiation Therapy, Seasons of High Incidence,
                Screening, Prognosis, High-Risk Factors, Synonyms \\
                \hline
            \end{tabularx}
        \end{minipage}%
    }
\end{table*}

\begin{table*}[htbp]
    \centering
    \makebox[\textwidth][c]{%
        \begin{minipage}{\textwidth}
            \captionsetup{width=\textwidth}
            \caption{Entity and Relation Types for Prompt-EEP.}
            \label{table:prompt_eep}

            \centering
            \normalsize
            \renewcommand{\arraystretch}{1.3}
            \begin{tabularx}{\textwidth}{
                >{\centering\arraybackslash}m{2.3cm}
                >{\raggedright\arraybackslash}X
            }
                \hline
                \multicolumn{2}{c}{\textbf{Prompt-EEP}} \\
                \hline

                Entity Type &
                Prognosis, Others, Disease, Examination,
                Surgical treatment, Location, Medication, Symptoms,
                Sociology, None, Epidemiology, Other treatments \\
                \hline

                Relation Type &
                Seasons of High Incidence, Medication Treatment,
                Common Groups, Related (Transformation),
                Survival Prognosis, Pathological Classification,
                Imaging Examination, Laboratory Examination,
                Medical History, Risk Assessment Factors, Synonyms,
                Prevalent Regions, Related (Causal), Etiology,
                Differential Diagnosis, Medical Department,
                Clinical Manifestations, Mortality Rate, Onset Location,
                Onset Age, Radiation Therapy, High-Risk Factors,
                Prognosis, Auxiliary Examination, Endoscopic Examination,
                Histological Examination, Surgical Treatment,
                Post-Treatment Symptoms, Comorbidities,
                Auxiliary Treatment, Screening, Prevention,
                Complications, Incidence, Gender Predisposition \\
                \hline
            \end{tabularx}
        \end{minipage}%
    }
\end{table*}

Table~\ref{table:DTRC} presents examples of the names of rare and common diseases included in the DTRC sub-dataset. In this sub-dataset, a total of 153 diseases are involved, with 121 rare diseases and 32 common diseases.

\begin{table*}[htbp]
    \centering
    \makebox[\textwidth][c]{%
        \begin{minipage}{\textwidth}
            \captionsetup{width=\textwidth}
            \caption{DTRC Covers 121 Types of Rare Diseases and 
            32 Types of Other Common Diseases.}
            \label{table:DTRC}

            \centering
            \normalsize
            \renewcommand{\arraystretch}{1.3}
            \begin{tabularx}{\textwidth}{
                >{\centering\arraybackslash}m{3cm}
                >{\raggedright\arraybackslash}X
            }
                \hline
                \multicolumn{2}{c}{\textbf{DTRC}} \\
                \hline

                Rare Diseases &
                21-Hydroxylase Deficiency (21-OHD), Albinism,
                Alport Syndrome, Amyotrophic Lateral Sclerosis (ALS),
                Angelman Syndrome (AS), Arginase Deficiency,
                Asphyxiating Thoracic Dystrophy,
                Atypical Hemolytic Uremic Syndrome (aHUS),
                Autoimmune Encephalitis (AE),
                Autoimmune Hypophysitis (AH),
                Autoimmune Insulin Receptopathy (AIR),
                $\beta$-Ketothiolase Deficiency (BKD),
                Biotinidase Deficiency (BTDD),
                Cardiac Ion Channelopathies (CICP),
                Primary Carnitine Deficiency (PCD),
                Castleman Disease (CD),
                Charcot-Marie-Tooth Disease (CMT),
                Citrullinemia (Cit-I),
                Adrenal Hypoplasia Congenita (AHC), \ldots,
                Congenital Hyperinsulinemic Hypoglycemia (CHI) \\
                \hline

                Common Diseases &
                Myelodysplastic Syndromes, Bladder Cancer,
                Mycoplasma Pneumoniae Pneumonia in Children,
                Cervical Cancer, Melanoma, Thyroid Tumor,
                Plaque-Induced Gingivitis, Lymphoma, Ovarian Cancer,
                Chronic Lymphocytic Leukemia,
                Chronic Myeloid Leukemia,
                Diffuse Large B-Cell Lymphoma, Glioma,
                Prostate Cancer, Breast Cancer, Renal Cancer,
                Esophageal Cancer, Hand, Foot, and Mouth Disease,
                Gastric Cancer, \ldots, Hemophilia A \\
                \hline
            \end{tabularx}
        \end{minipage}%
    }
\end{table*}

\onecolumn
\section{Dataset Examples}
\label{app:dataset-examples}

Table~\ref{table:sample} provides data samples from some sub-datasets. Each sample includes three parts: instruction, input, and output, with the input part being optional.

\begingroup
\small
\renewcommand{\arraystretch}{1.15}
\setlength{\tabcolsep}{6pt}
\begin{longtable}{>{\raggedright\arraybackslash}p{2.5cm}|
  >{\raggedright\arraybackslash}p{\dimexpr\textwidth-2.5cm-4\tabcolsep-\arrayrulewidth\relax}}
\caption{Representative Samples from Different Sub-datasets of CMed-Eval}\label{table:sample}\\
\toprule
                \textbf{Sub-dataset} & \textbf{Example} \\
\midrule\endfirsthead
\caption[]{Representative Samples from Different Sub-datasets of CMed-Eval (continued)}\\
\toprule\textbf{Sub-dataset} & \textbf{Example} \\\midrule\endhead
\midrule\multicolumn{2}{r}{\small Continued on next page}\\\endfoot
\bottomrule\endlastfoot

                Prompt-ELGP (NER) &
                \texttt{\color{blue}Instruction}:
                Extract possible entities and entity types from the text below.
                Answer in the format (entity@@entity type). The optional entity
                types are ['Other Treatment', 'Surgical Treatment',
                'Epidemiology', 'Sociology', 'Location', 'Prognosis',
                'Disease', 'Examination', 'Symptoms', 'Drug', 'Others'].

                \texttt{\color{blue}Input}:
                Conclusion Gallstones can cause varying degrees of mucosal
                damage, and atypical hyperplasia of the mucosa is a
                precancerous lesion of gallbladder cancer.

                \texttt{\color{blue}Output}:
                (Mucosal damage@@Symptoms), (Gallstones@@Disease)
                \\
                \midrule

                Prompt-ELGP (RE-json) &
                \texttt{\color{blue}Instruction}:
                Extract possible relational triples from the text below and
                answer in the format of a JSON string:
                [\{'head\_entity':'','relation':'','tail\_entity':''\}].
                The relation can be selected from the list ['Stage',
                'Gender Prevalence', 'Complications', 'Surgical Treatment',
                'Cause', 'Transmission Mode', 'High Incidence Areas',
                'Post-Treatment Symptoms', 'Chemotherapy',
                'Pathophysiology', 'Incidence', 'Medical History',
                \ldots, 'High-Risk Factors', 'Synonyms'].

                \texttt{\color{blue}Input}:
                The result After gallbladder stones are examined by
                cholangioscopy through the cystic duct, the cystic duct is
                ligated. For bile duct stones \ldots selective primary suture
                of the bile duct is performed.

                \texttt{\color{blue}Output}:
                [\{'head\_entity': 'Gallbladder stones',
                'relation': 'Endoscopic Examination',
                'tail\_entity': 'Cholangioscopy'\}]
                \\
                \midrule

                Prompt-Yidu (AE) &
                \texttt{\color{blue}Instruction}:
                Please provide the attribute entities and their types
                contained in the following sentences in the format
                (Attribute Entity@@Attribute Type). The list of optional
                attribute types is: [Primary Tumor Location,
                Primary Lesion Size, Metastasis Location].

                \texttt{\color{blue}Input}:
                Follow-up examination after chemotherapy for right lung
                cancer: 1. Irregular hypermetabolic mass in the right hilar
                region invading the hilum, pleura, and mediastinum, with
                unclear boundaries from the thoracic aorta. Right lung
                atelectasis. 2. Metastasis to the right pleura; right pleural
                effusion. 3. Multiple bone metastases. 4. Multiple small
                nodules in the left lung with no significant hypermetabolism,
                primarily considered as metastases \ldots radioactive uptake.

                \texttt{\color{blue}Output}:
                (Right lung@@primary tumor site),
                (Right pleura@@metastatic site),
                (Bone@@metastatic site),
                (Left lung@@metastatic site)
                \\
                \midrule

                Prompt-CMID &
                \texttt{\color{blue}Instruction}:
                Provide the medical intent of the following sentence.
                Select the intent label from the list below:
                [Condition-Definition, Condition-Cause,
                Condition-Clinical Manifestations,
                Condition-Related Conditions, \ldots,
                Others-Sexual Health, Others-Comparison,
                Others-Indeterminate]. The label before the hyphen is the
                primary category, and the label after the hyphen is the
                secondary category.

                \texttt{\color{blue}Input}:
                Sentence: Can taking Fuming capsules help with retinal blood
                vessel atrophy caused by heart disease?
                \textbackslash n Label:

                \texttt{\color{blue}Output}:
                Drug-Indications
                \\
                \midrule

                Prompt-CTS &
                \texttt{\color{blue}Instruction}:
                Please output the standardized clinical terms for the
                following descriptions:

                \texttt{\color{blue}Input}:
                Permanent Dual-Chamber Cardiac Pacemaker Implantation

                \texttt{\color{blue}Output}:
                Permanent Dual-Chamber Pacemaker Insertion
                \\
                \midrule

                DTRC &
                \texttt{\color{blue}Instruction}:
                Here are the clinical manifestations and symptoms of a rare
                disease. Please identify and provide the name of this disease.

                \texttt{\color{blue}Input}:
                Clinical Manifestations. The average onset age is 30 years,
                with cases being rare in patients under 10 and over 50 years
                old. The prevalence is higher in females than in males, with
                a female-to-male ratio of (1.4 to 2.3):1. The disease often
                has an acute or subacute onset, characterized by multiple
                locations in \ldots Clinical manifestations are diverse, with
                common symptoms including visual impairment, double vision,
                sensory disturbances in limbs, motor dysfunction in limbs,
                ataxia, and bladder or rectal dysfunction.

                \texttt{\color{blue}Output}:
                Here is the name of this disease:\textbackslash n
                Multiple Sclerosis (MS)
                \\
                
\end{longtable}
\endgroup

\end{document}